\documentclass[11pt,a4paper]{article}
\PassOptionsToPackage{hyphens}{url}
\usepackage{times}
\usepackage{amsmath}

\usepackage{amsfonts}
\usepackage{graphicx,xcolor}
\usepackage[preprint]{acl}
\hypersetup{colorlinks=true,linkcolor=darkblue,citecolor=darkblue,urlcolor=darkblue,pdfborder={0 0 0},linkbordercolor={1 0 0},citebordercolor={0 0.76 0},urlbordercolor={0 0.68 0.82},bookmarksnumbered=true,pdfauthor={Haofeng Guo},pdftitle={Improving MiniCPM5-1B Reasoning with Dual-Track Distillation, Tiny Giant, and Mosaic Decode}}
\graphicspath{{figures/}}
\usepackage{caption}
\usepackage{booktabs}
\usepackage{colortbl}
\usepackage{tabularx}
\usepackage{array}
\usepackage{cuted}
\usepackage{needspace,placeins,multicol}
\usepackage{tikz}
\usetikzlibrary{arrows.meta,positioning}

\definecolor{ocean}{HTML}{126A68}
\definecolor{indigo}{HTML}{425A91}
\definecolor{loss}{HTML}{B65335}
\definecolor{slate}{HTML}{65758C}
\arrayrulecolor{slate}
\definecolor{ink}{HTML}{1F2933}
\definecolor{muted}{HTML}{52606D}
\definecolor{rule}{HTML}{CBD2D9}

\newcolumntype{Y}{>{\raggedright\arraybackslash}X}
\newcolumntype{R}[1]{>{\raggedleft\arraybackslash}p{#1}}

\title{Improving MiniCPM5-1B Reasoning with Dual-Track Distillation, Tiny Giant, and Mosaic Decode}
\author{Haofeng Guo}

\DeclareRobustCommand{\reportlink}[2]{\hyperlink{#1}{#2}}
\newcommand{\reporttarget}[1]{\hypertarget{#1}{}}
\newcounter{reportalgorithm}
\begin{document}

\maketitle
\raggedbottom

\begin{abstract}
We train two MiniCPM5-1B students by on-policy distillation using offline reasoning traces from Claude Opus 4.7 and reference solutions from HanReason Mosaic 228K, respectively. Each student minimizes reverse KL divergence on its own prefixes. Fusing their LoRA updates raises accuracy on MMLU-ProX-Lite-zh from 24.32\% to 30.44\%. Our Tiny Giant harness rotates reasoning roles, weights votes by trace completion and verifiable evidence, and stops when the leading answer meets both a support threshold and a margin threshold. Tiny Giant achieves 36.90\% accuracy, exceeding single-pass inference by 6.46 percentage points and SiftSC by 3.40 points. Our Mosaic Decode engine combines draft predictions and retrieved continuations in a tree that the main model verifies in parallel. A custom two-stage CUDA argmax kernel accelerates next-token selection. Mosaic Decode reaches a peak BF16 throughput of 319.79 tokens/s on an RTX 4060 Laptop GPU, $6.46\times$ the peak throughput of Transformers with SDPA.
\end{abstract}

\section{Introduction}\label{nav:introduction-1}

We study three questions for MiniCPM5-1B. Can offline traces improve reasoning? How much can a task-specific harness improve accuracy given ample inference time? How fast can the model decode on low-cost hardware (Figure~\ref{fig:main})?

\textbf{Distillation from offline traces.}
We fine-tune one teacher on Claude traces~\cite{claudetraces} and give the other HanReason references in context~\cite{hanreason}. Each student learns teacher predictions along its own reasoning prefixes. Fusing their updates raises accuracy from 24.32\% to 30.44\%.

\textbf{Tiny Giant for the fused model.}
Tiny Giant rotates roles across independent attempts and weights votes by trace completion and arithmetic consistency. On MMLU-ProX-Lite-zh it achieves 36.90\%, gaining 6.46 points over direct inference and 3.40 over SiftSC while using about 1.70 times as many thinking tokens as SiftSC.

\textbf{Faster decoding.}
Mosaic Decode verifies a tree of draft and retrieved continuations in parallel to commit multiple tokens per round. Fused kernels reduce memory traffic, a static KV cache reuses prefixes, and CUDA Graphs reduce launch overhead. A custom two-stage CUDA argmax selects the highest-scoring token.
\begin{strip}
\centering
\definecolor{ocean}{HTML}{126A68}
\definecolor{indigo}{HTML}{425A91}
\definecolor{loss}{HTML}{B65335}
\definecolor{slate}{HTML}{65758C}
\begin{tikzpicture}[x=1cm,y=1cm,font=\fontsize{8.5}{10}\selectfont\bfseries,text=ink,
 every node/.style={inner sep=1pt},head/.style={anchor=west,font=\bfseries\small},
 flow/.style={line width=.65pt,-{Latex[length=1.5mm]}},
 guide/.style={draw=slate!65,densely dashed,thin}]
\foreach \x/\id/\title in {0/a/Dual-track distillation,6.1/b/Tiny Giant,11.65/c/Mosaic Decode}{
\node[head] at (\x,3.91) {\large\id\quad\small\title};
}
\foreach \x in {5.85,11.4}\draw[rule] (\x,-.18)--(\x,4.11);
\node[anchor=south west,inner sep=0pt] at (0,-.17) {\includegraphics[width=5.76cm]{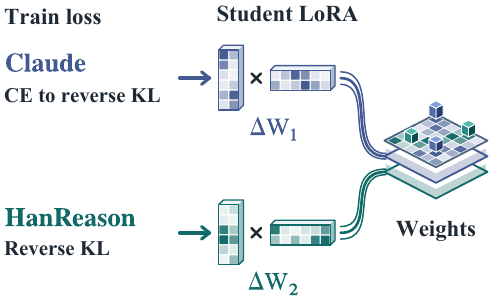}};
\foreach \x/\unit/\gain in {6.22/Accuracy/+6.46 pp,11.77/Peak BF16 ({tokens/s})/6.46$\times$}{
\node[anchor=west,text=slate] at (\x,3.28) {\unit};
\node[anchor=east,text=ocean,font=\bfseries\small] at (\x+4.96,3.28) {\gain};
}
\foreach \x/\y/\w/\name/\val/\col in {
6.22/2.31/3.16/Greedy/30.44\%/indigo,
6.22/1.39/3.48/SiftSC/33.50\%/slate,
6.22/.47/3.83/Tiny Giant/36.90\%/ocean}{
\node[anchor=west] at (\x,\y+.33) {\name};
\fill[\col,rounded corners=.6pt] (\x,\y-.1) rectangle ++(\w,.2);
\node[anchor=east,text=\col,font=\bfseries\small] at (\x+4.96,\y) {\val};
}
\foreach \y/\name/\val/\col in {2.81/Transformers (SDPA)/49.53/indigo,.39/Mosaic Decode/319.79/ocean}{
\node[anchor=west,text=\col,font=\bfseries] at (11.77,\y) {\name};
\node[anchor=east,text=\col,font=\bfseries\small] at (16.73,\y) {\val};
}
\pgfmathsetmacro{\basewidth}{49.53/319.79*3.83}
\fill[indigo,rounded corners=.6pt] (11.77,2.43) rectangle ++(\basewidth,.18);
\fill[ocean,rounded corners=.6pt] (11.77,.01) rectangle ++(3.83,.18);
\draw[flow,ocean,line width=1pt] (12.08,2.26)--(12.08,.63);
\foreach \y/\opt in {2.10/Fused kernels,1.70/Static KV cache,1.30/CUDA Graph reuse,.90/Two-stage CUDA argmax}{
\fill[ocean] (12.08,\y) circle (1.65pt);
\node[anchor=west] at (12.38,\y) {\opt};
}
\end{tikzpicture}
\captionof{figure}{(a) \reportlink{fusion}{Dual-track distillation and fusion}. (b) Tiny Giant \reportlink{accuracy}{gains 6.46 percentage points} over greedy decoding on MMLU-ProX-Lite-zh. (c) \reportlink{kernels}{Four tree verification optimizations} and \reportlink{peak}{peak BF16 throughput} on an RTX 4060 Laptop GPU~\cite{mosaicdecode}.}
\label{fig:main}

\end{strip}

\section{Related Work}\label{nav:related-1}

\textbf{Reasoning in small models.}
DeepSeek-R1~\cite{deepseekr1distill} used supervised fine-tuning on filtered reasoning examples to produce DeepSeek-R1-Distill-Qwen-1.5B from Qwen2.5-Math-1.5B. We also use offline data. Our students generate their own steps and receive next-token distributions from frozen teachers at those steps.

\textbf{Student sampling and distillation.}
\citet{agarwal2023} supervised student-generated sequences with a teacher. MiniLLM~\cite{gu2023} studied reverse KL distillation. Context distillation~\cite{context} and reference-guided self-distillation~\cite{selfdistill} give teachers information unavailable to students. HanReason supplies reference solutions for this purpose.

\textbf{Low-rank adaptation and fusion.}
LoRA~\cite{hu2021} factors updates into two low-rank matrices. Model Soups~\cite{soups} averages weights fine-tuned from a common pretrained model. Task Arithmetic~\cite{taskarith} treats parameter differences after fine-tuning as task vectors. We take a weighted sum of two LoRA updates.

\needspace{3\baselineskip}\textbf{Answer selection.}
Self-consistency~\cite{wangsc} samples several paths and selects by answer agreement. Questions differ in how much compute they need~\cite{scaling}. SiftSC~\cite{siftsc} gates an initial draft and resamples questions requiring review. Tiny Giant~\cite{tinygiant} checks accumulated vote weights after each call.

\textbf{Speculative decoding and block verification.}
Speculative decoding~\cite{leviathan2022} verifies a draft continuation in parallel in one main-model pass. Longer runs of matches reduce serial steps. REST~\cite{rest} retrieves continuations and EAGLE~\cite{eagle} predicts from intermediate representations. Our single-path decoder retrieves from history and follows consecutive greedy matches.
\par\smallskip
\textbf{Parallel tree verification.}
SpecInfer~\cite{specinfer} organizes proposals into a shared-prefix tree for parallel verification. Medusa~\cite{medusa} uses multiple prediction heads and tree attention. Mosaic Decode~\cite{mosaicdecode} combines a lightweight draft head and retrieval in one tree. A draft branch can keep matching when the main model diverges from retrieval.
\section{Dual-Track Reasoning Distillation}\label{nav:distillation-1}
\label{sec:train}

\subsection{Overview}\label{nav:distillation-2}
MiniCPM5-1B~\cite{minicpm5} is a Llama-style causal language model with 24 Transformer decoder layers and hidden size 1,536. Each layer uses grouped-query attention (GQA)~\cite{ainsliegqa} with 16 query heads and two key-value heads of dimension 128. Eight query heads share each key-value pair. The feedforward network uses a SwiGLU gated MLP with intermediate size 4,608. The model uses RMSNorm and rotary position embeddings (RoPE)~\cite{roformer}.

We train two LoRA students from the same MiniCPM5-1B checkpoint using different sources of supervision. Each student generates its own reasoning trace for a question. A frozen teacher predicts a next-token distribution at each prefix, which guides updates to the student adapter. We then combine the two updates by weighted addition (Figure~\ref{fig:main}(a)). Appendices~\ref{app:symbols} and~\ref{app:train-details} give the notation and training settings.

\subsection{Offline Data and Student Supervision}\label{nav:distillation-4}

\textbf{Claude Rollout.}
We fine-tune MiniCPM5-1B on offline Claude reasoning traces~\cite{claudetraces} with supervised learning. The resulting teacher predicts the next token given the original question and each prefix of the student's rollout.

\textbf{HanReason Rollout.}
We place the reference chain of thought from HanReason Mosaic 228K~\cite{hanreason} in the teacher context. The frozen base model predicts the next token using the reference and the steps already generated by the student.

Both students see only the question and their own prefixes. For a given prefix, the teacher distributions are
\begin{equation}\label{eq:teacher}
T_t=\begin{cases}
p_\phi(\cdot\mid x,y_{<t}) & \text{Claude},\\
p_0(\cdot\mid r,x,y_{<t}) & \text{HanReason}.
\end{cases}
\end{equation}

\subsection{Reverse KL on Fixed Prefixes}\label{nav:distillation-5}

Each student first generates a trace from the question. At every step we compare the full student and teacher next-token distributions and average reverse KL divergence over all valid thinking positions in the batch.
\begin{align}
d_i(v)&=\label{eq:ratio}\log S_i(v)-\log T_i(v),\\
K_i&=\label{eq:div}D_{\rm KL}(S_i\Vert T_i)=\sum_{v\in\mathcal V}S_i(v)d_i(v),\\
\mathcal L&=\label{eq:kl}\frac{1}{N}\sum_{i=1}^{N}K_i.
\end{align}
Each position receives equal weight, so longer traces contribute more supervision. Holding the prefix and teacher distribution fixed, differentiating the softmax gives
\begin{equation}
\label{eq:grad}\frac{\partial\mathcal L}{\partial z_i(v)}
=\frac{S_i(v)}{N}\big[d_i(v)-K_i\big].
\end{equation}
The gradient for a token logit is positive when its log probability ratio exceeds its expectation $K_i$ under $S_i$ and negative when it falls below that mean. Every candidate thus receives feedback, including tokens absent from the sampled trace. Appendix~\ref{app:rollout} describes blockwise computation.

\begin{figure*}[t]
\centering
\includegraphics[width=\linewidth]{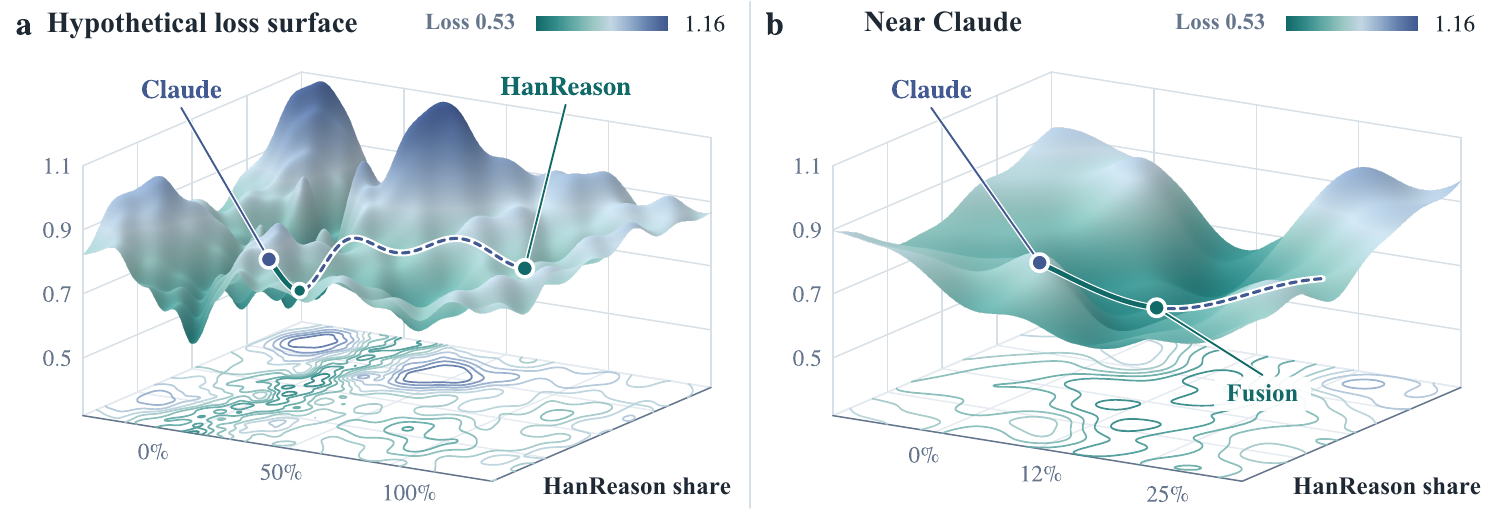}
\caption{Hypothetical loss surface for weight interpolation. The horizontal, vertical, and depth axes show the HanReason share, loss, and orthogonal perturbation. Panels show (a) the full surface and (b) a close-up near Claude.}
\label{fig:geometry}
\end{figure*}

\subsection{Weight Fusion}\label{nav:distillation-7}\reporttarget{fusion}
Model Soups~\cite{soups} showed that averaging models fine-tuned from a common initialization can outperform the best individual model. \citet{akiba2024} used evolutionary search to optimize merging recipes for language models.

We hypothesize that even when two short fine-tuning runs yield modest results, an intermediate point on the line between their checkpoints can outperform both. If evaluating several mixtures takes less time than training and evaluating another model, a search over mixture weights could replace some repeated fine-tuning runs.

Lower training loss did not always predict higher accuracy (Appendix~\ref{nav:selection-2}). We therefore selected each checkpoint by accuracy (Appendix~\ref{nav:selection-4}). We varied the two LoRA weights and evaluated each mixture without retraining (Appendix~\ref{app:grid}).

We scale each left factor by its LoRA scale and mixture weight, then concatenate the factors.
\begin{align}
B_*&=\label{eq:left}[\,\lambda s_1 B_1\quad (1-\lambda)s_2 B_2\,],\\
A_*&=\label{eq:right}[\,A_1^\top\quad A_2^\top\,]^\top,\\
B_*A_*&=\lambda\Delta W_1+(1-\lambda)\Delta W_2,\label{eq:merge}\\
W_*&=\label{eq:merged}W_0+B_*A_*.
\end{align}
The block product preserves both weighted updates. Averaging $A$ and $B$ separately would introduce cross terms $B_1A_2$ and $B_2A_1$ absent from training.

Each adapter has rank 16, so the combined update has rank at most 32.

\subsection{Single-Pass Evaluation}\label{nav:distillation-8}
Table~\ref{tab:result} reports greedy accuracy for both checkpoints on MMLU-ProX-Lite-zh~\cite{mmluprox,mmluproxdata}. Appendix~\ref{app:eval} describes the prompt, generation budget, and scoring protocol.
\par\medskip\noindent\begin{minipage}{\linewidth}
\centering\small
\begin{tabular*}{.83\linewidth}{@{\extracolsep{\fill}}lr@{}}
\toprule
Checkpoint & Accuracy\\
\midrule
Claude & 30.27\%\\
HanReason & 23.47\%\\
\bottomrule
\end{tabular*}
\captionof{table}{Single-pass accuracy before fusion.}\label{tab:result}
\end{minipage}\par\medskip

The fused model~\cite{distilledmodel} achieves 30.44\% accuracy, 6.12 points above the base and 0.17 points above Claude. Appendix~\ref{app:single-details} gives full results.

\subsection{Geometry of Weight Fusion}\label{sec:geometry}
The loss between two checkpoints can fall below the loss at either endpoint. Linear interpolation gives
\begin{equation}\label{eq:line}
W(t)=W_C+t(W_H-W_C),\quad t=1-\lambda.
\end{equation}
For a differentiable loss $J$ on a shared validation set, consider the directional derivative at Claude.
\begin{equation}\label{eq:slope}
\left.\frac{d J(W(t))}{dt}\right|_{t=0}
=\langle\nabla J(W_C),W_H-W_C\rangle_F.
\end{equation}
A negative inner product implies that a small step toward HanReason reduces loss. Loss may rise again farther along the segment, leaving an interior region below both endpoints (Figure~\ref{fig:geometry}).

The surface illustrates this possibility. We selected the mixture by measured accuracy and did not measure the surface or directional derivative.

\section{Tiny Giant}\label{nav:tiny-giant-1}
\label{sec:tiny-giant}

\subsection{Routing Requests}\label{nav:tiny-giant-2}
Tiny Giant~\cite{tinygiant} routes requests to independent sampling or iterative review.

\begin{figure*}[t]
\centering
\includegraphics[width=.95\linewidth]{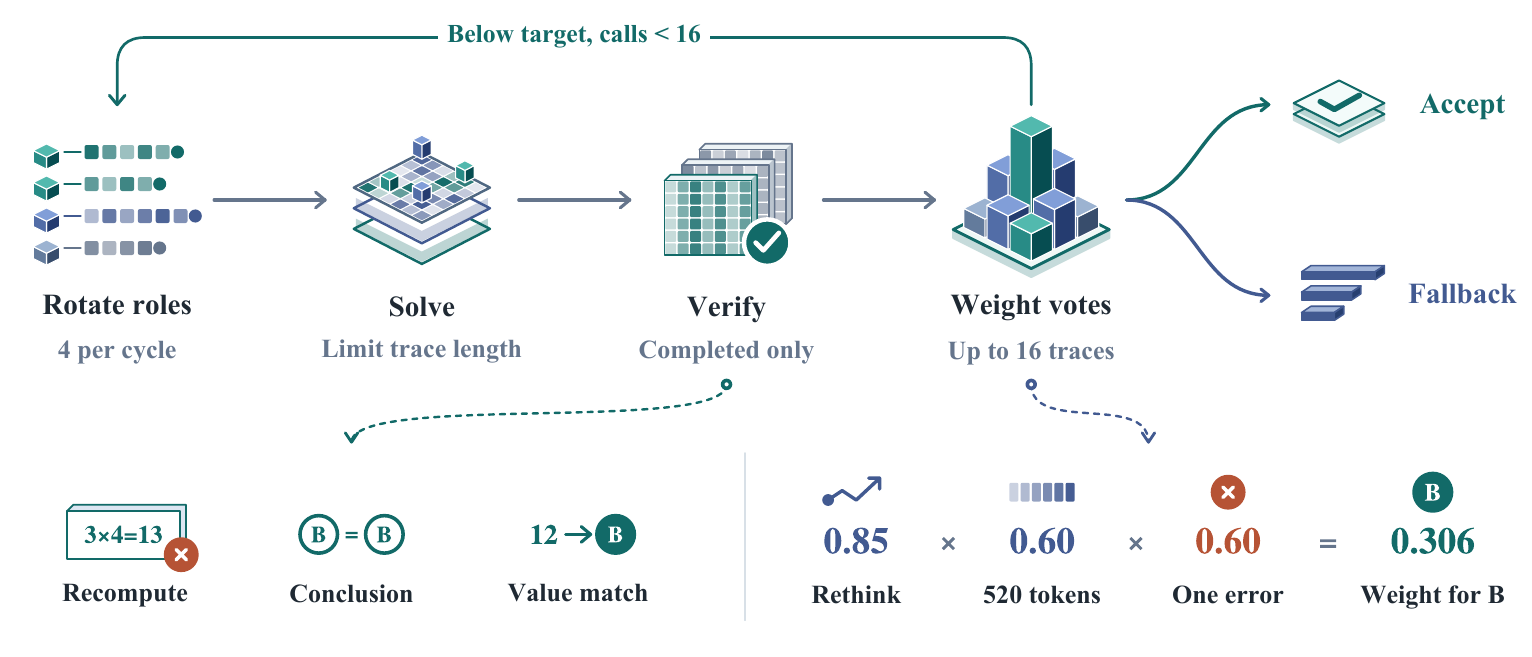}
\caption{A 520-token trace ends naturally and selects B (12). One arithmetic error reduces its evidence factor to 0.6. The role, length, and evidence factors give B a vote weight of $0.85\times0.6\times0.6=0.306$.}
\label{fig:tiny-choice}
\end{figure*}

\begin{figure*}[t]
\centering
\includegraphics[width=.95\linewidth]{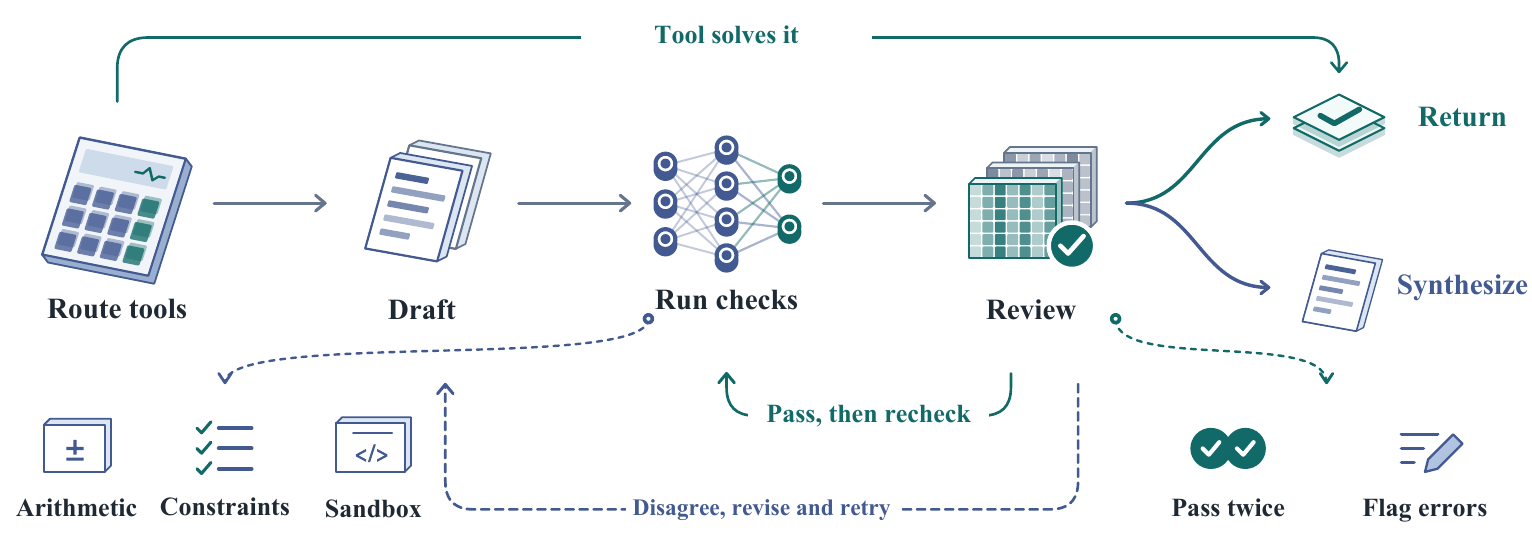}
\caption{General verification workflow. Complete tool results bypass model review. Otherwise the model revises its answer using programmatic checks.}
\label{fig:tiny-general}
\end{figure*}

For single-answer questions with ordered options and no conversation history or tool instructions, Tiny Giant combines independent attempts by weighted voting (Figure~\ref{fig:tiny-choice}). Other requests undergo iterative review using previous answers and verification records (Figure~\ref{fig:tiny-general}).

\subsection{Role Scheduling and Answer Extraction}\label{nav:tiny-giant-3}

Each cycle starts with two independent attempts. A third call encourages an alternative step-by-step solution and a fourth checks conditions and calculations. Each role sees the original question without other answers. The controller updates votes after each call and can stop mid-cycle.

A trace ends naturally upon an end-of-thinking marker or EOS. The controller truncates repetitive traces and those reaching the budget. In either case the decoder selects the highest-logit valid option at the end of reasoning.

\needspace{8\baselineskip}
\subsection{Evidence, Voting, and Stopping}\label{nav:tiny-giant-4}

All valid answers count in fallback voting. Only naturally completed traces receive a weight based on role, length, and evidence. We sum weights by option.
\begin{align}
w_j&=r_{\mathrm{role},j}\,\ell(n_j)\,e_j,\label{eq:weight}\\
W_a&=\sum_{j\in\mathcal C_a}w_j.\label{eq:vote}
\end{align}

Early stopping requires both the leading weight and its margin over the runner-up to reach their thresholds.
\begin{equation}\label{eq:stop}
W_{(1)}\ge \theta \quad\land\quad W_{(1)}-W_{(2)}\ge \delta.
\end{equation}
At the call limit, the controller uses the leading weight to decide whether to fall back to vote counts. Appendix~\ref{app:tg-details} provides rules and examples.

\subsection{Accuracy}\label{nav:tiny-giant-7}
On MMLU-ProX-Lite-zh, Tiny Giant raises the fused model's accuracy from 30.44\% to 36.90\%, exceeding SiftSC by 3.40 percentage points (Table~\ref{tab:tiny-giant}).

\par\medskip\noindent\begin{minipage}{\linewidth}
\centering\small
\begin{tabular*}{.88\linewidth}{@{\extracolsep{\fill}}lr@{}}
\toprule
Inference method & Accuracy\\
\midrule
Single pass & 30.44\%\\
SiftSC & 33.50\%\\
Tiny Giant & \textbf{36.90\%}\\
\bottomrule
\end{tabular*}
\captionof{table}{Accuracy with identical model weights.}\label{tab:tiny-giant}
\end{minipage}\par\medskip
See Appendix~\ref{nav:tg-details-results} for paired results and token use.

\begin{figure*}[t]
\centering
\includegraphics[width=.94\textwidth]{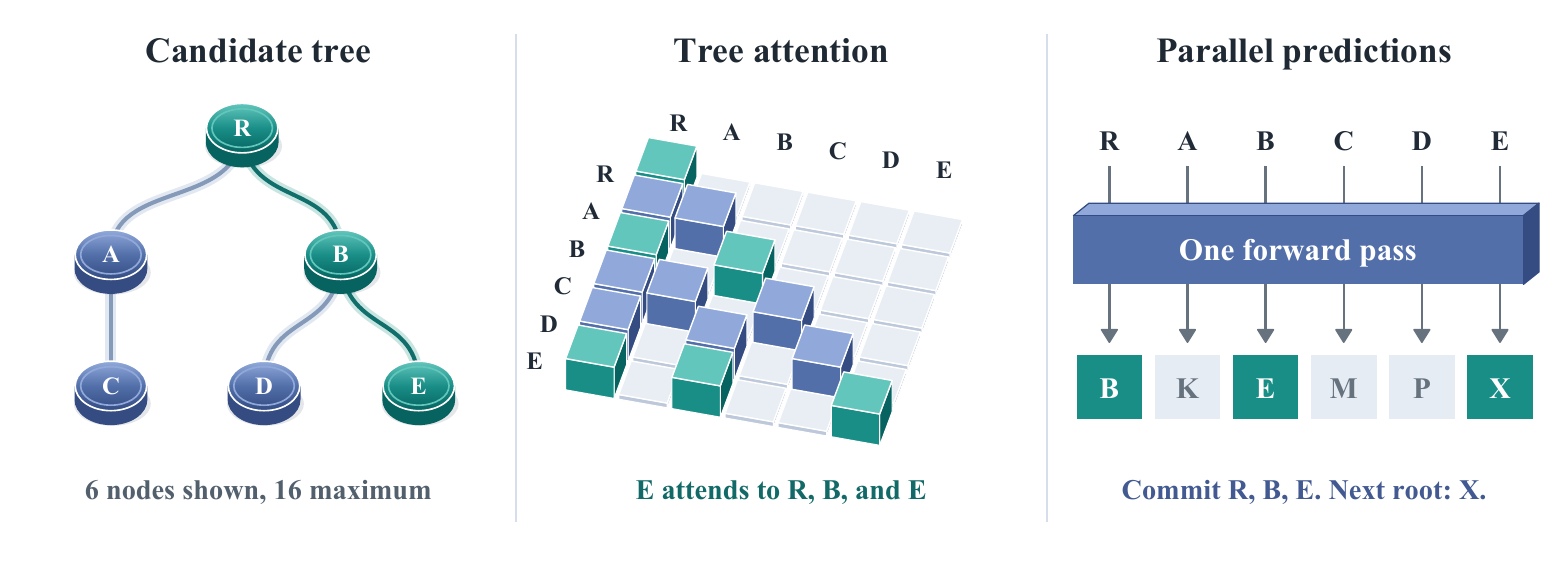}
\caption{Parallel tree verification in Mosaic Decode~\cite{mosaicdecode}. From left to right, the candidate tree, attention mask, and next-token predictions. The main model matches and commits $R\to B\to E$, reserving the out-of-tree prediction $X$ as the next root.}
\label{fig:mosaic}
\end{figure*}

\section{Mosaic Decode}\label{nav:inference-1}
\label{nav:mosaic-1}
Greedy decoding normally produces one token per forward pass. Mosaic Decode~\cite{mosaicdecode} combines a two-step draft head with retrieved continuations. Following SpecInfer~\cite{specinfer}, the main model verifies several paths in a single pass and commits consecutive matches.

\subsection{Building the Candidate Tree}\label{nav:mosaic-2}
In Figure~\ref{fig:mosaic}, the model has already selected $R$. A decoder that proposes only $R\to A\to C$ must stop at $R$ if the model predicts $B$ next. By also testing $R\to B\to E$, the verifier can accept three tokens even when the first proposal misses.

The root, or anchor, is the first greedy prediction after prefill or the previous round's first prediction outside the tree. The draft head combines intermediate and final hidden states with the anchor embedding. It predicts successors of the anchor, then conditions on its top choice to propose the next step. The retriever also looks up matching suffixes in an offline table and the conversation history.

Continuations share nodes until their first difference. After a split, identical tokens retain distinct contexts. Draft rank, retrieval quality, and agreement across sources determine which branches to expand first. The tree holds up to 16 nodes including the root (Appendix~\ref{app:proposals}).

\subsection{Branch Isolation and Path Commitment}\label{nav:mosaic-3}
Nodes occupy physical slots $l+i$ in write order and use rotary positions $l+d_i$ based on depth. Thus siblings $A$ and $B$ occupy distinct slots with identical position indices. Each node sees shared history, its ancestors, and itself. The mask and attention weights are
\begin{align}
M_{ij}&=\begin{cases}0,&j\in\mathcal H\cup P(i),\\
-\infty,&j\notin\mathcal H\cup P(i),\end{cases}\label{eq:mask}\\
\alpha_{ij}&=\operatorname{softmax}_{j}
\left(\frac{q_i^\top k_j}{\sqrt{d_h}}+M_{ij}\right).\label{eq:attn}
\end{align}
The mask assigns zero attention weight to other branches. A triangular mask based on slot order alone would expose $E$ to previously written $A$ and $C$, changing its context.

The main model predicts a successor for every node in parallel. Starting at the root, the verifier follows matching children. Here $R$ predicts $B$, $B$ predicts $E$, and $E$ predicts $X$ outside the tree. The verifier commits $R,B,E$ and reserves $X$ for the next round.

\begin{figure*}[t]
\centering
\includegraphics[width=.93\linewidth]{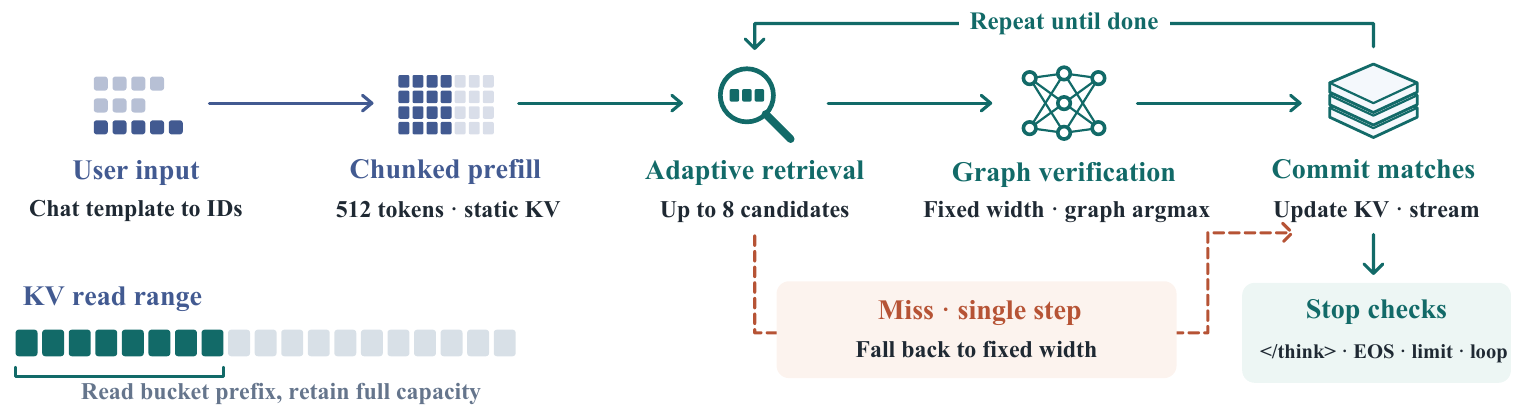}
\caption{Single-path BF16 decoding. Retrieval misses trigger single-step generation.}
\label{fig:inference_pipeline}
\end{figure*}

\subsection{KV Cache Trimming and Graph Reuse}\label{nav:inference-3}
A compaction kernel appends the accepted keys and values to the history in path order. In Figure~\ref{fig:mosaic}, the offsets of $R,B,E$ change from $(0,2,4)$ to $(0,1,2)$, freeing slots for reuse.

Scanning all $C$ slots of a static KV cache penalizes short inputs (Table~\ref{tab:kv_capacity}). For $l$ committed tokens and verification width $w$, we select the smallest bucket in $\mathcal B$ covering $l+w$ slots, falling back to $C$.
\begin{equation}\label{eq:bucket}
e=\min\big(\{b\in\mathcal B:b\ge l+w\}\cup\{C\}\big).
\end{equation}
Cache addresses remain fixed. Attention reads the first $e$ slots and masks unwritten positions within the bucket.

Trimming reduces scored position pairs from $wC$ to $we$. Let $f$ be the fraction of the original step time spent scoring these pairs. Assuming this cost scales linearly with read length and other costs stay fixed, the estimated step speedup is
\begin{equation}\label{eq:speed}
S_{\rm step}\approx\frac{1}{(1-f)+f\,e/C}.
\end{equation}
Longer contexts leave fewer slots to skip. Speedup approaches one as reads approach full capacity.

We cache CUDA Graphs by verification width and bucket bound $(w,e)$. Different committed lengths can replay the same graph if width and bucket agree.

\subsection{Fused Kernels and Two-Stage Argmax}\label{nav:mosaic-4}\reporttarget{kernels}
We fuse RoPE with KV writes, residual addition with normalization, and SwiGLU gating with multiplication to reduce intermediate memory traffic. Our CUDA argmax first finds a winner in each vocabulary block in parallel and then selects the global winner.

\subsection{Decoding Throughput}\label{nav:mosaic-5}\reporttarget{peak}
Unless a stopping condition applies, a round commits the root and all consecutive matches, so $c_t=1+a_t$. We compute throughput from actual commits after enforcing stop markers and remaining budgets.
\begin{equation}\label{eq:tps}
\mathrm{TPS}=\frac{\sum_t c_t}{\sum_t \tau_t}
=\frac{\bar c}{\bar\tau}.
\end{equation}
Adding branches changes both acceptance and verification cost~\cite{sequoia}. Throughput rises only if the average number of tokens committed per round grows proportionally faster than latency.

\textbf{Identical outputs.}
Bucketed reads raise BF16 throughput from 32.70 to 101.55 tokens/s (Table~\ref{tab:speed}). Figure~\ref{fig:inference_pipeline} shows the single-path decoder. Appendices~\ref{nav:inference-5} and~\ref{nav:inference-6} give the algorithm and ablation.

\par\medskip\noindent\begin{minipage}{\linewidth}
\centering\small\setlength{\tabcolsep}{3pt}
\begin{tabular*}{\linewidth}{@{\extracolsep{\fill}}lr@{}}
\toprule
Cache reads & Tokens/s\\
\midrule
Full & 32.70\\
Bucketed & \textbf{101.55}\\
\bottomrule
\end{tabular*}
\captionof{table}{BF16 throughput for identical inputs and outputs, excluding prefill.}\label{tab:speed}
\end{minipage}\par\medskip

\textbf{Peak tree decoding throughput.}
On an RTX 4060 Laptop GPU, Mosaic Decode reaches 319.79 tokens/s in BF16, $6.46\times$ the peak of Transformers with SDPA (Table~\ref{tab:mosaic}).

\begin{table}[ht]
\centering\small
\begin{tabular}{@{}lr@{}}
\toprule
Backend & Tokens/s\\
\midrule
Transformers (SDPA) & 49.53\\
Mosaic Decode & \textbf{319.79}\\
\bottomrule
\end{tabular}
\caption{Reported peak BF16 throughput~\cite{mosaicdecode} on Windows with an RTX 4060 Laptop GPU (8 GB).}
\label{tab:mosaic}
\end{table}

\section{Discussion and Limitations}\label{nav:discussion-1}
\textbf{What a checkpoint contributes to fusion.}
The HanReason and Claude students scored 23.47\% and 30.27\%, respectively. Yet the fused model reached 30.44\% on the questions used to select the mixture, 0.17 percentage points above Claude. A checkpoint's standalone accuracy may therefore be a poor guide to its contribution. One hypothesis is that some $t\in(0,1)$ on the path in Equation~\eqref{eq:line} satisfies
\[
J(W(t))<\min\{J(W_C),J(W_H)\}.
\]
This would give the mixture lower validation loss than either endpoint. Lower loss alone does not guarantee higher accuracy.

\textbf{Inference cost.}
Tiny Giant aims to maximize accuracy within a thinking-token budget. Accuracy rose from 30.44\% to 36.90\%, but the additional attempts increased inference cost. A single pass requires one call per question. Tiny Giant can make up to 16 calls when the evidence remains inconclusive.

\textbf{Speed and task cost.}
We measured peak throughput with greedy decoding. Tiny Giant samples multiple traces, so end-to-end time also depends on calls per question, prefill, and within-batch parallelism.

\section{Conclusion}\label{nav:discussion-2}
We trained two MiniCPM5-1B students using offline Claude traces and HanReason reference chains of thought, then fused their weight updates. On MMLU-ProX-Lite-zh, single-pass accuracy rose from 24.32\% to 30.44\% and mean thinking length fell by 25.66\%.

Mosaic Decode reaches a peak of 319.79 tokens/s in BF16 on an RTX 4060 Laptop GPU using tree verification and custom CUDA kernels. Tiny Giant rotates roles, weights votes by evidence, and stops independently for each question, raising accuracy to 36.90\% on the same benchmark.

Changing distillation hyperparameters requires retraining, whereas fixed checkpoints suffice to evaluate new fusion ratios and voting rules. We searched only a subset of the settings and chose the rest heuristically.

We plan to tune distillation and fusion on independent validation data, then optimize voting and stopping jointly to reduce the number of calls needed at each accuracy target.

\onecolumn
\begin{multicols}{2}
{\small\setlength{\bibsep}{1pt}\bibliography{references}}
\end{multicols}

\onecolumn\appendix
\section{Notation and Equation Index}\label{app:symbols}\reporttarget{symbols}
\begingroup
\small
\newcommand{\jump}[1]{\hyperref[eq:#1]{(\ref*{eq:#1})}}
\renewcommand{\arraystretch}{1.42}
\noindent\begin{tabularx}{\linewidth}{@{}p{4.25cm}Y r@{}}
\toprule
Symbols & Definition & Equations\\
\midrule\multicolumn{3}{@{}l}{\textbf{Dual-track distillation}}\\
$x,r,y_{<t}$ & Question, offline reference reasoning, and student prefix before step $t$. & \jump{teacher}\\
$\phi,p_\phi,p_0$ & Frozen fine-tuned teacher parameters and next-token distributions of the teacher and original base model. & \jump{teacher}\\
$T_t,i$ & Teacher distribution at generation step $t$ and index over valid thinking positions in the batch. & \jump{teacher}\\
$\mathcal V,u,v,N$ & Allowed vocabulary, two tokens in it, and total valid thinking positions per update. & \jump{kl}\\
$S_i,T_i,z_i$ & Student distribution, teacher distribution, and unnormalized student logits. & \jump{grad}\\
$d_i(v),K_i,\mathcal L$ & Student minus teacher log probability for $v$, position-wise reverse KL, and mean divergence over valid positions. & \jump{ratio} \jump{div}\\
$u_t,m_t,W_o$ & Reference token at step $t$, reasoning mask (Appendix~\ref{app:train-details}), and output projection matrix. & \jump{tf}\\
\midrule\multicolumn{3}{@{}l}{\textbf{Weight fusion}}\\
$\Delta W_j=s_j B_j A_j$ & Indices 1 and 2 denote Claude and HanReason. $s_j$ scales the low-rank factors $B_j,A_j$. & \jump{left} \jump{right}\\
$W_0,B_*,A_*,W_*$ & Original projection, concatenated left and right factors, and fused projection. & \jump{merge} \jump{merged}\\
$W_C,W_H,\lambda,t$ & Merged student weights and respective Claude and HanReason shares $\lambda$ and $t=1-\lambda$. & \jump{line}\\
$J,\nabla J,\langle U,V\rangle_F$ & Shared differentiable validation loss, weight gradient, and Frobenius inner product summed over entries and layers. & \jump{slope}\\
\midrule\multicolumn{3}{@{}l}{\textbf{Tiny Giant}}\\
$r_{\mathrm{role},j},n_j,\ell(n_j),e_j$ & Role weight, thinking length, length factor, and evidence factor for trace $j$. The three factors multiply to give $w_j$. & \jump{weight}\\
\reporttarget{symvote}$N_a,\mathcal C_a,C_a,W_a$ & Valid votes for $a$, naturally completed traces selecting $a$, their count $|\mathcal C_a|$, and total weight. & \jump{vote}\\
$W_{(1)},W_{(2)},\theta,\delta$ & Leading and runner-up weights, minimum weight, and minimum margin for early stopping. & \jump{stop}\\
\midrule\multicolumn{3}{@{}l}{\textbf{Mosaic Decode}}\\
\reporttarget{symkv}$C,l,w,\mathcal B,b,e$ & Cache capacity, committed length, verification width, bucket bounds, candidate bound, and actual read bound, with $l+w\le C$. & \jump{bucket}\\
$f,S_{\rm step}$ & Fraction of original step time linear in read length and ratio of step times before and after trimming. & \jump{speed}\\
$M_{\mathrm{KV}},L,H_{\mathrm{KV}},b_{\mathrm{elem}}$ & Cache bytes, layers, KV heads per layer, and bytes per element. $d_h$ is head dimension and $C$ counts slots. & \jump{memory}\\
$k,m,a$ & Candidate cap, retrieved count, and consecutive matches. Verification width including the anchor is $m+1$. & App.~\ref{nav:inference-5}\\
\reporttarget{symtree}$i,j,d_i,P(i),M_{ij},\mathcal H$ & Query node, attended node, query depth, inclusive root path, additive mask, and shared history positions. & \jump{mask}\\
$q_i,k_j,d_h,\alpha_{ij}$ & Single-head query, key, head dimension, and attention weight normalized over history and tree nodes. & \jump{attn}\\
$a_t,c_t,\tau_t,\bar c,\bar\tau$ & Consecutive matches after the root, committed tokens and seconds in round $t$, and mean commits and time per round. & \jump{tps}\\
\bottomrule
\end{tabularx}
\endgroup

\setlength{\textfloatsep}{10pt}
\setlength{\dbltextfloatsep}{10pt}
\setlength{\intextsep}{7pt}
\captionsetup{skip=4pt}
\twocolumn[{\begin{minipage}{\textwidth}
\section{Training Data and Configuration}\label{app:train-details}\reporttarget{data-split}
\begingroup
\centering\small
\begin{tabularx}{\linewidth}{@{}p{3.1cm} Y R{2.3cm} R{1.5cm} R{1.2cm} R{1.5cm}@{}}
\toprule
Track & Data & Train / held out & Budget & Steps & Selected \\
\midrule
Claude Rollout & 8,124 Claude traces~\cite{claudetraces} & 6,224/343 & 2,048 & 389 & 110 \\
HanReason Rollout & HanReason Mosaic 228K~\cite{hanreason}, 160 examples per domain across 42 domains (6,720 total) & 6,384/336 & 2,304 & 399 & 80 \\
\bottomrule
\end{tabularx}
\captionof{table}{Training data, thinking budgets, and checkpoint steps selected for fusion. The split gives training and held-out counts.}
\label{tab:data}
\endgroup\par

We retained 6,567 Claude traces after removing duplicates, empty responses, refusals, truncated traces, and overly long examples. We sampled equally from 42 HanReason domains. We split both datasets by question to prevent overlap and excluded held-out examples from checkpoint selection.

\par\medskip\end{minipage}}]
\fontsize{10.5}{12.3}\selectfont
\subsection{Teacher Fine-Tuning and Student Initialization}
We freeze the base model and fit a teacher LoRA adapter to offline Claude traces. We compute cross-entropy only over reasoning tokens, using the prompt as context.

For reference sequence $u$, let $m_t$ indicate reasoning positions. The teacher objective is
\begin{equation}\label{eq:tf}
\mathcal L_{\mathrm{TF}}=-\frac{\sum_t m_t\log p_\phi(u_t\mid u_{<t})}{\sum_t m_t}.
\end{equation}

We then freeze the teacher and initialize a fresh student adapter on the original base model. The local teacher scores student prefixes.

\subsection{Aligning Generation Steps}
Only the HanReason teacher sees the reference chain of thought. Because prompt lengths differ, we align next-token distributions by generation step so both models condition on the same student prefix.

At generation step $t$, the teacher sees $(r,x,y_{<t})$ and the student sees $(x,y_{<t})$. We skip the respective prompts before aligning logits.

\subsection{Training Settings}\label{nav:distillation-6}
\noindent\begin{minipage}{\linewidth}\small
\begin{tabular*}{\linewidth}{@{\extracolsep{\fill}}lrr@{}}
\toprule
Setting & Teacher & Students\\
\midrule
LoRA rank / $\alpha$ & 16 / 32 & 16 / 32\\
Dropout & 0.05 & 0\\
Learning rate & $10^{-4}$ & $2\times10^{-5}$\\
Steps & 389 & Table~\ref{tab:data}\\
\bottomrule
\end{tabular*}\end{minipage}
Both students use 16 rollouts per step and seed 42.

\subsection{Rollout Updates and Gradients}\label{app:rollout}
After sampling, we treat student prefixes as fixed inputs. Both models compute probabilities over the same valid vocabulary. Gradients flow only through student predictions.
\par\smallskip\noindent\textbf{Blockwise backpropagation.}

Let $W_o$ denote the output projection. We compute both distributions in blocks of 128 positions, immediately multiply logit gradients by $W_o$, and retain only hidden-state gradients for backpropagation. For vocabulary size $V$, the buffer scales as $128V$ per block, excluding activations, optimizer states, and caches.

\begin{center}
\begin{minipage}{.98\linewidth}
\small\hrule\smallskip
\refstepcounter{reportalgorithm}\textbf{Algorithm \thereportalgorithm\quad One rollout update}\par
\smallskip\hrule\smallskip
\textbf{Inputs}\quad 16 questions, frozen teacher, student LoRA.\par
1.\ Sample at temperature 1. Record valid reasoning positions and their count $N$.\par
2.\ Split into microbatches by token limit, retaining the original $N$.\par
3.\ Feed both models each microbatch of student prefixes. The HanReason teacher also sees $r$.\par
4.\ Compute $K_i$ and hidden-state gradients blockwise. Normalize by $N$ and accumulate student parameter gradients.\par
5.\ Clip the gradient norm to 1 and take one optimizer step.\par
\smallskip\hrule
\end{minipage}
\end{center}

A shared denominator preserves relative position weights across partitions. Separate normalization would overweight shorter microbatches.

\begin{figure*}[!t]
\centering
\includegraphics[width=.95\linewidth]{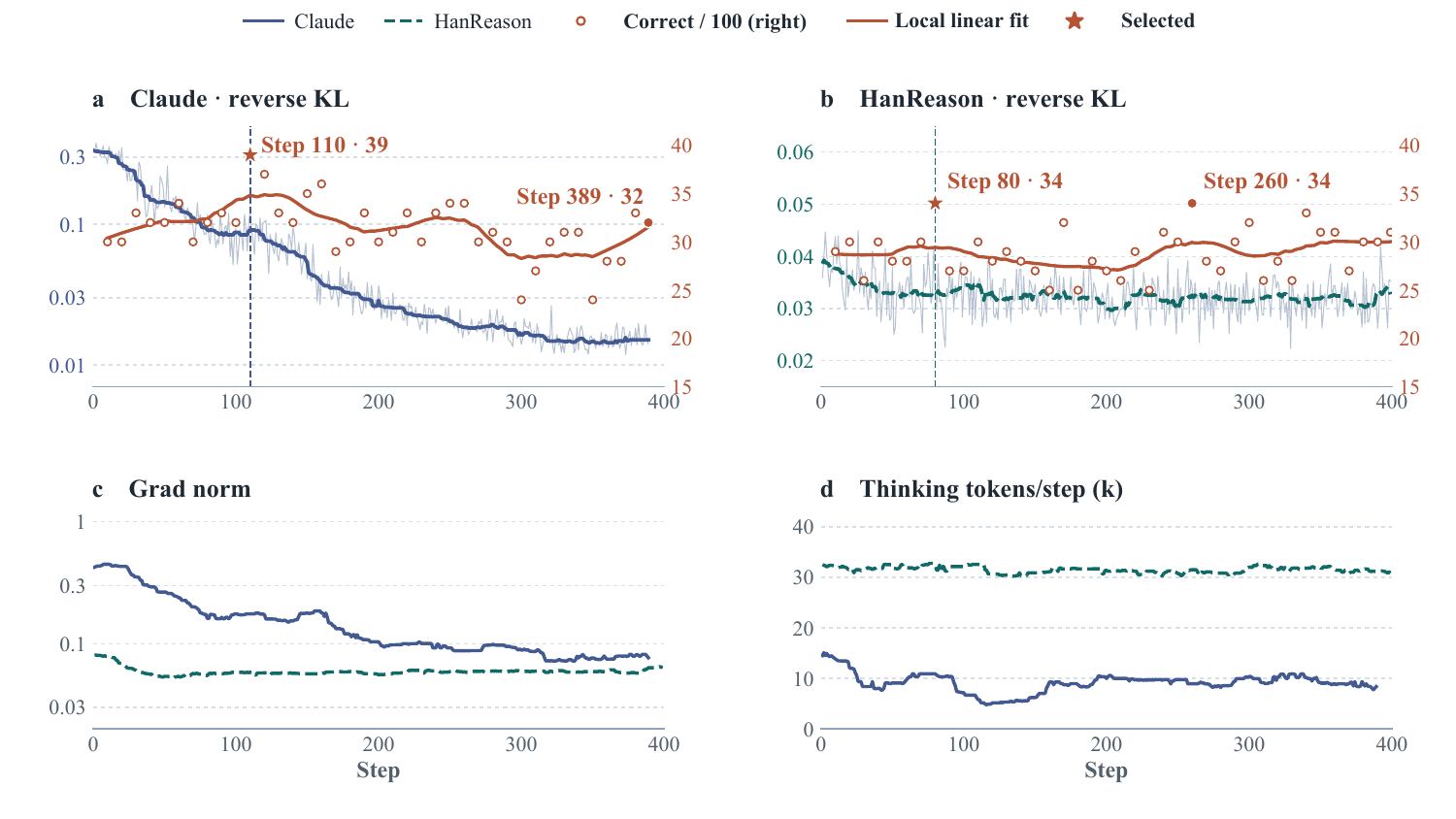}
\caption{Top panels show reverse KL on the left axis (log scale for Claude) and correct answers on 100 questions on the right. Orange dots denote scores, orange curves fit the nearest nine checkpoints, and stars mark selected checkpoints. Colored loss curves show 21-step rolling medians of the gray per-step losses.}
\label{fig:training_dynamics}
\end{figure*}
\section{Training Dynamics and Weight Fusion}\label{nav:selection-1}
\subsection{Training Loss and Reasoning Length}\label{nav:selection-2}

The students see similar numbers of prompts. HanReason generates 1,956 thinking tokens per question on average and Claude generates 579, using 84.9\% and 28.3\% of their respective budgets.

\begin{table}[ht]
\centering\small\setlength{\tabcolsep}{4pt}
\begin{tabular}{@{}lrrrr@{}}
\toprule
Track & Steps & KL & Grad. norm & Length\\
\midrule
Claude & 1--40 & .26217 & .3975 & 11,883\\
 & 350--389 & .01536 & .0846 & 9,139\\
HanReason & 1--40 & .03641 & .0690 & 31,595\\
 & 360--399 & .03187 & .0605 & 31,070\\
\bottomrule
\end{tabular}
\caption{Means over the first and last 40 steps. Length sums thinking tokens across 16 prompts per step.}\label{tab:windows}
\end{table}

Between these windows (Table~\ref{tab:windows}), reverse KL falls by 94.1\% for Claude and 12.5\% for HanReason (Figure~\ref{fig:training_dynamics}). The teachers differ, so we interpret trends within each track.

From step 110 to step 389, reverse KL for the Claude student fell from 0.1220 to 0.0141, but its score dropped from 39 to 32 correct answers.

\subsection{Checkpoint Selection}\label{nav:selection-4}
We used 100 of the 588 evaluation questions to screen checkpoints (Figure~\ref{fig:checkpoint_sweep}). We selected step 110 for Claude. HanReason scores 34 at both steps 80 and 260. Concern about overfitting based on loss curves (Figure~\ref{fig:training_dynamics}) led us to choose step 80 heuristically. Step 260 ultimately answers eight more questions correctly on the full set (Table~\ref{tab:checkpoint}).

\noindent\begin{minipage}{\linewidth}
\centering
\includegraphics[width=\linewidth]{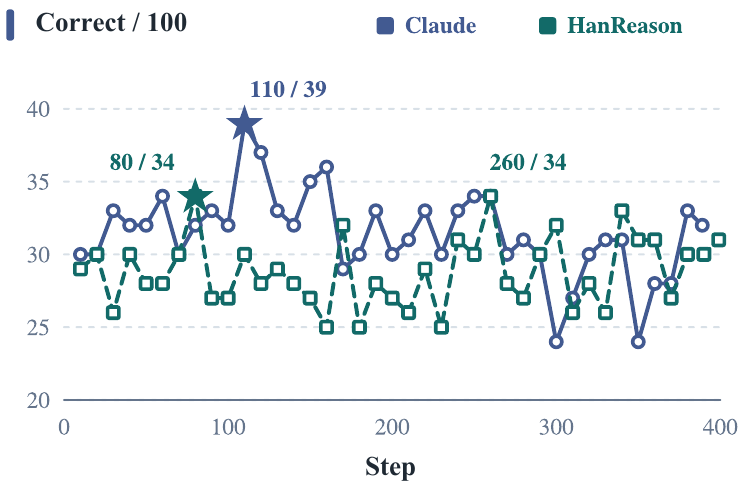}
\captionof{figure}{Selection scores by step. Stars mark the checkpoints used for fusion.}
\label{fig:checkpoint_sweep}
\end{minipage}\par

\noindent\begin{minipage}{\linewidth}
\centering\small
\setlength{\tabcolsep}{3pt}\begin{tabular}{@{}lrrrr@{}}
\toprule
Student & Step & Subset & Full & Mean tokens \\
\midrule
Claude & 110 & 39/100 & 178/588 & 606.83 \\
HanReason & 80 & 34/100 & 138/588 & 950.10 \\
HanReason & 260 & 34/100 & 146/588 & 946.53 \\
\bottomrule
\end{tabular}
\captionof{table}{Correct answers and mean thinking lengths for shortlisted checkpoints.}
\label{tab:checkpoint}
\end{minipage}\par

\subsection{Fusion Ratio and Accuracy}\label{nav:selection-5}
\label{app:grid}

Fixing Claude step 110 and HanReason step 80, we sweep the Claude share from 80\% to 98\% in two-point increments, assigning the remainder to HanReason. We select the ratio with the most correct answers on all 588 questions (Figure~\ref{fig:grid}).

\noindent\begin{minipage}{\linewidth}
\centering
\includegraphics[width=\linewidth]{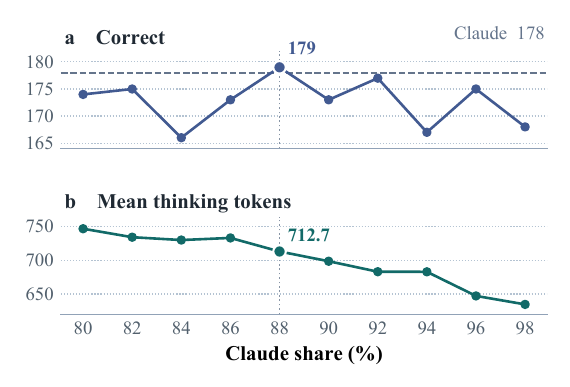}
\captionof{figure}{Correct answers and mean thinking length at ten ratios. The dashed line marks Claude alone.}\label{fig:grid}
\end{minipage}

The 88\% Claude and 12\% HanReason mixture scores 179, one more than Claude alone. Both neighboring ratios score 173. We used the same 588 questions for selection and reporting.

At 92\% Claude, the model averages 682.84 thinking tokens, saving about 30 per question but answering two fewer correctly.

\section{Single-Pass Evaluation}\label{nav:evaluation-1}
\label{app:eval}

\subsection{Data and Prompt}\label{nav:evaluation-2}

MMLU-ProX-Lite-zh~\cite{mmluproxdata} contains 588 single-answer questions across 14 subjects. We prepend this zero-shot prompt to each question and its options (English translation).
\begin{quote}\small\raggedright
Think through and solve the following multiple-choice question. Give only the letter of the correct option as your final answer.
\end{quote}

\subsection{Generation and Scoring}\label{nav:evaluation-3}

We use BF16 greedy decoding in batches of 128 with up to 1,024 thinking tokens per question. On early termination or budget exhaustion, the evaluator supplies any missing end-of-thinking marker and reads the answer after that marker.

The evaluator selects the highest-logit valid letter and requires an exact match with the key. Length excludes stop markers. We report natural endings and budget exhaustion separately to distinguish complete from truncated reasoning.

\subsection{Accuracy and Thinking Length}\label{app:single-details}
With the same thinking budget (Table~\ref{tab:result-full}), the base, Claude, HanReason, and fused models answer 143, 178, 138, and 179 questions correctly, respectively. Fusion uses about 106 more thinking tokens per question than the Claude checkpoint.
\begin{table}[!t]
\centering\small\setlength{\tabcolsep}{3pt}
\begin{tabular*}{\linewidth}{@{\extracolsep{\fill}}lrrr@{}}
\toprule
Model & Accuracy & Tokens & Natural end\\
\midrule
MiniCPM5-1B & 24.32\% & 958.69 & 15.99\%\\
Claude (110) & 30.27\% & 606.83 & 48.13\%\\
HanReason (80) & 23.47\% & 950.10 & 18.03\%\\
Fused & \textbf{30.44\%} & 712.70 & 48.47\%\\
\bottomrule
\end{tabular*}
\caption{Accuracy, mean thinking tokens, and natural completion rate.}\label{tab:result-full}
\end{table}

\subsection{Paired Outcomes by Subject}\label{nav:distillation-9}
\par\smallskip\noindent\textbf{Paired comparisons.}

A gain occurs when fusion corrects an error by the comparison model. A loss is the reverse.

\begin{table}[ht]
\centering\small
\begin{tabular}{@{}lrrrr@{}}
\toprule
Model & Both right & Gains & Losses & Both wrong\\
\midrule
Base &106&73&37&372\\
Claude 110 &131&48&47&362\\
HanReason 80 &108&71&30&379\\
\bottomrule
\end{tabular}
\caption{Paired outcomes against three models. Gains and losses refer to fusion.}\label{tab:paired}
\end{table}

As Table~\ref{tab:paired} shows, fusion corrects 73 base errors and loses 37 previously correct answers. Against Claude, it gains 48 and loses 47, a net gain of one. A two-sided exact McNemar test finds no significant accuracy difference ($p=1.000$).

\par\smallskip\noindent\textbf{Subject breakdown.}

\begin{figure*}[!t]
\centering
\includegraphics[width=\linewidth]{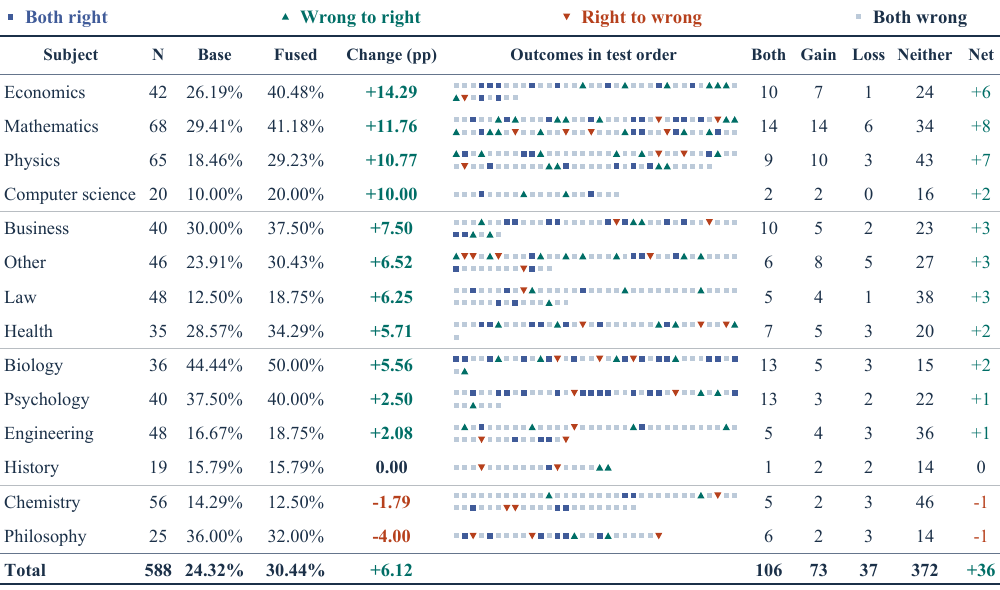}
\caption{Change in accuracy from the base model to the fused model by subject.}\label{fig:subjects}
\end{figure*}
Accuracy rises in 11 subjects, holds steady in one, and falls in two (Figure~\ref{fig:subjects}). Mathematics, physics, and economics account for 21 of the 36 net gains.

Economics shows the largest increase at 14.29 percentage points. Depending on subject size, one question shifts accuracy by 1.47 to 5.26 points.
Mathematics contributes the largest net gain (eight questions). In history, two gains and two losses cancel out.

\subsection{Thinking Length and Termination}\label{nav:evaluation-5}
Fusion saves 246 thinking tokens per question on average (25.66\%). The number of questions using fewer than 512 tokens rises from 33 (5.6\%) to 226 (38.4\%). The number reaching the limit falls from 494 to 300 (Table~\ref{tab:termination}).
\begin{table}[ht]
\centering\small
\begin{tabular}{@{}lrrr@{}}
\toprule
Model & Natural & At limit & Other\\
\midrule
Base &94&494&0\\
Claude 110 &283&245&60\\
HanReason 80 &106&482&0\\
Fused &285&300&3\\
\bottomrule
\end{tabular}
\caption{Termination under a 1,024-token budget. Each row totals 588 questions.}\label{tab:termination}
\end{table}

All 94 base responses below the limit ended naturally (15.99\% of questions). Of 288 fused responses below the limit, 285 ended naturally (48.47\% of all questions). The remaining three fall under Other.

\par\smallskip\noindent\textbf{Termination transitions by question.}

\begin{table}[ht]
\centering\small\setlength{\tabcolsep}{3.5pt}
\begin{tabular}{@{}llrrrr@{}}
\toprule
Base & Fused & Items & Base & Fused & Net\\
\midrule
Limit & Natural &203&35&72&$+37$\\
Limit & Limit &289&40&43&$+3$\\
Limit & Other &2&0&0&$0$\\
Natural & Natural &82&62&58&$-4$\\
Natural & Limit &11&5&5&$0$\\
Natural & Other &1&1&1&$0$\\
\midrule
Total &&588&143&179&$+36$\\
\bottomrule
\end{tabular}
\caption{Joint termination status. The last three columns give correct counts and the change after fusion.}\label{tab:transition}
\end{table}

When we group questions by how the fused model stopped, natural endings account for 33 of the 36 net gains (Table~\ref{tab:transition}). This post hoc comparison does not establish causality.
Of 494 questions where the base model exhausted its budget, 203 end naturally after fusion. Accuracy here rises from 17.24\% to 35.47\%, a gain of 37. On the 82 questions where both end naturally, correct answers fall from 62 to 58. These opposing changes yield the net gain of 33.

On the 289 questions where both exhaust the budget, fusion achieves only 14.88\% accuracy.

\begin{figure}[ht]
\centering
\includegraphics[width=1\linewidth]{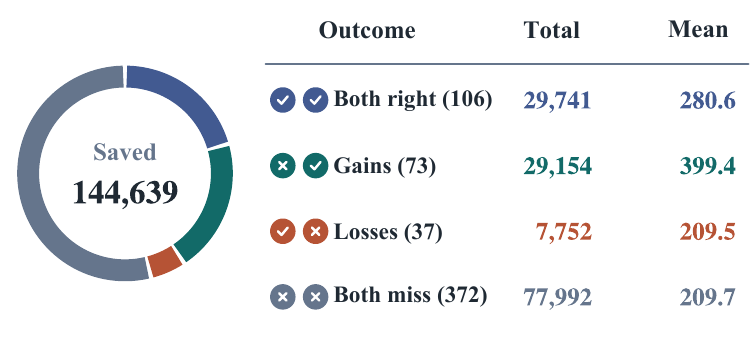}
\caption{Net thinking tokens saved (base minus fused, including negative differences). Sectors show group contributions. Icons indicate base and fused correctness from left to right. Counts appear in parentheses.}
\label{fig:savings}
\end{figure}

\textbf{Thinking tokens saved.}
Figure~\ref{fig:savings} groups questions by correctness. Corrected errors save the most per question (399.4 tokens). Questions both models miss form the largest group and account for 53.9\% of total savings.

\section{Tiny Giant Evaluation and Case Studies}\label{app:tg-details}
\subsection{Role Schedule and Voting Parameters}\label{app:voting}
All roles in Table~\ref{tab:roles} sample at temperature $0.7$, top-$p=0.9$, and top-$k=40$. Each 1,024-token budget includes the fixed reasoning prefix. We check stopping conditions after every call, allowing up to 16 calls per question.

\par\smallskip
\noindent\begin{minipage}{\linewidth}
\centering\small
\begin{tabularx}{\linewidth}{@{}lYr@{}}
\toprule
Role & Prompt & Weight\\
\midrule
Solve & Sample twice from the original question & 1.00\\
Rethink & Add an English step-by-step prefix to encourage another approach & 0.85\\
Check & Verify conditions and calculations first & 0.85\\
\bottomrule
\end{tabularx}
\captionof{table}{Role order per cycle and base weights for naturally completed traces.}\label{tab:roles}
\end{minipage}\par\medskip

\textbf{Length and evidence.}
Lengths up to 450, from 451 to 700, and above 700 tokens receive factors of 1, 0.6, and 0.3. The evidence factor starts at 1. Multiply by 0.6 per arithmetic contradiction (up to two), by 0.6 if the stated conclusion conflicts with the selected letter, and by 0.5 if the final value uniquely matches another option. The minimum is 0.2. Missing evidence incurs no penalty.

\textbf{Stopping and fallback.}
Equation~\eqref{eq:stop} uses weight threshold $\theta=1.8$ and margin $\delta=0.85$. At the call limit, if the top weight reaches 0.9, rank options by descending $W_a,C_a,N_a$ in lexicographic order. Below 0.9, rank by $C_a,N_a$ if any trace ended naturally. Otherwise select the most frequent valid answer.

\begin{figure*}[!t]
\centering
\begin{tikzpicture}[x=1cm,y=1cm,font=\fontsize{8.5}{10}\selectfont\bfseries,text=ink,
 every node/.style={inner sep=1pt},head/.style={anchor=west,font=\bfseries\small}]
\node[head] at (0,5.35) {\large a\quad\small Answers and vote weights by call};
\node[head] at (12.35,5.35) {\large b\quad\small Decision at the call limit};
\draw[rule] (12.08,-.12)--(12.08,5.55);
\foreach \i/\letter in {1/A,2/B,3/A,4/A,5/B,6/B,7/I,8/J,9/B,10/A,11/B,12/A,13/A,14/I,15/I,16/A}{
 \pgfmathsetmacro{\xx}{.91+.65*\i}
 \draw[rule!55] (\xx,.53)--(\xx,3.68);
 \node[text=muted] at (\xx,4.78) {\i};
 \ifnum\i=6 \def\shade{ocean}\else\ifnum\i=11 \def\shade{ocean}\else\ifnum\i=8 \def\shade{indigo}\else\def\shade{white}\fi\fi\fi

 \def\plain{white}
 \ifx\shade\plain
  \node[circle,draw=slate!55,text=slate,minimum size=4.4mm] at (\xx,4.22) {\letter};
 \else
  \node[circle,fill=\shade,text=white,minimum size=4.4mm,font=\bfseries\footnotesize] at (\xx,4.22) {\letter};
 \fi
}
\node[anchor=west,text=muted] at (0,4.78) {Call};
\node[anchor=west] at (0,4.22) {Vote};
\foreach \y/\v in {.53/0,1.97/0.9,3.41/1.8}{
 \draw[slate!70,densely dashed] (1.18,\y)--(11.62,\y);
 \node[anchor=east,text=muted] at (1.02,\y) {\v};
}
\node[anchor=west,text=muted,fill=white] at (1.36,3.41) {Early stopping threshold};
\node[anchor=west,text=muted,fill=white] at (1.36,1.97) {Weighted fallback};
\draw[slate,line width=.8pt] (1.56,.53)--(11.31,.53);
\draw[indigo,line width=1.1pt] (6.11,.53)--(6.11,1.346)--(11.31,1.346);
\draw[ocean,line width=1.2pt] (4.81,.53)--(4.81,1.49)--(8.06,1.49)--(8.06,1.9796)--(11.31,1.9796);
\foreach \x/\y/\c in {4.81/1.49/ocean,6.11/1.346/indigo,8.06/1.9796/ocean,11.31/1.9796/ocean,11.31/1.346/indigo}
 \fill[\c] (\x,\y) circle (2.1pt);
\node[text=ocean,anchor=east] at (4.75,1.31) {B +0.600};
\node[text=indigo,anchor=west] at (6.18,1.08) {J +0.510};
\node[text=ocean,anchor=west] at (8.02,2.28) {B +0.306};
\node[text=muted,anchor=west] at (1.18,.13) {All A and I traces exhaust the budget and carry zero weight.};
\foreach \x/\name in {12.87/Choice,13.98/Valid,15.14/Done,16.28/Weight}
 \node[text=muted] at (\x,4.78) {\name};
\draw[rule] (12.43,4.49)--(16.86,4.49);
\foreach \y/\a/\n/\m/\w/\c in {4.13/A/7/0/0.000/slate,3.57/B/5/2/0.906/ocean,3.01/I/3/0/0.000/slate,2.45/J/1/1/0.510/indigo}{
 \foreach \x/\v in {12.87/\a,13.98/\n,15.14/\m,16.28/\w}
 \node[text=\c,font=\small\bfseries] at (\x,\y) {\v};
}
\draw[rule] (12.43,2.09)--(16.86,2.09);
\node[text=ocean,font=\Large\bfseries] at (14.64,1.42) {$0.906\geq 0.9$};
\node[text=ocean,font=\small\bfseries] at (14.64,.72) {Fallback selects B};
\node[text=muted] at (14.64,.13) {Correct answer B};
\end{tikzpicture}
\caption{A business question where majority and weighted voting disagree. Filled markers indicate natural endings and open markers indicate budget exhaustion. Only traces 6, 8, and 11 contribute weight.}
\label{fig:tiny-giant-flow}
\end{figure*}
\subsection{Three Decision Examples}\label{nav:tiny-giant-5}

\textbf{Agreement triggers early stopping.}
On a biology question, two independent traces end naturally and select E. Their combined weight of 2.0 triggers early stopping with the correct answer.

\textbf{Complete traces outweigh a truncated majority.}
Figure~\ref{fig:tiny-giant-flow} illustrates a business question from the test set. Option A leads with seven votes, all from traces that exhausted the budget.

Two complete traces give B a combined weight of 0.906, below the early threshold of 1.8 but above the fallback threshold of 0.9. After 16 calls the controller selects B correctly.

\textbf{Early stopping can preserve a mistaken consensus.}
The first independent attempt selects the correct D and the second selects A, each with weight 1.0. The alternative approach adds 0.85 to A. With 1.85 and a margin of exactly 0.85, A wins. SiftSC accepts the correct draft D. Even several natural endings cannot guarantee that the weighted leader is correct.

\subsection{Accuracy and Inference Cost}\label{nav:tg-details-results}\reporttarget{accuracy}

We alternate batches of four questions between Tiny Giant and SiftSC, keeping question order, fused weights, the BF16 backend, and answer extraction fixed.
\par\smallskip
\textbf{SiftSC sampling budget.}
We selected a gate threshold of 1.0 on 70 validation questions. Each question starts with a greedy draft. The score is 1 if reasoning fails to end naturally or checks reveal a contradiction, and otherwise equals one minus draft confidence. At threshold, the controller samples five fresh traces using the same role cycle, weighting, and fallback as Tiny Giant. The draft does not vote.

The draft and first group each allow 1,024 thinking tokens per trace. If none of the five traces ends naturally, we sample five more at 2,048 tokens each. We use the second group if any trace ends naturally and otherwise revert to the first. Of 588 questions, 300 use the draft directly, 194 require one group, and 94 trigger a second.

\textbf{Accuracy and cost.}

Greedy decoding answers 179 questions correctly (30.44\%). Tiny Giant answers 217 correctly (36.90\%) with the same weights, gaining 6.46 percentage points. Tiny Giant uses up to 16 calls per question.

\begin{figure*}[!t]
\centering
\includegraphics[width=\linewidth]{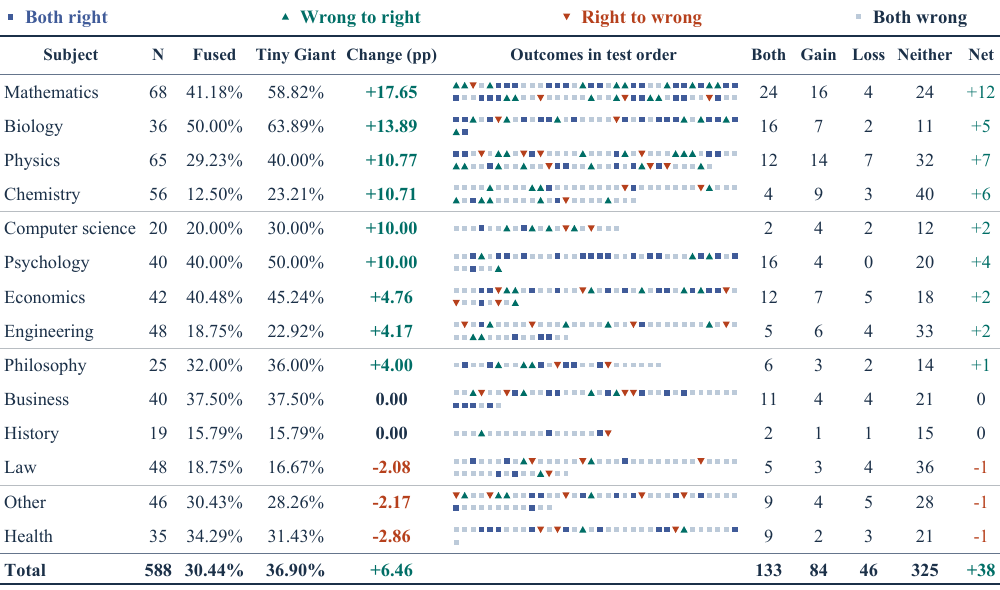}
\caption{Change in accuracy from single-pass decoding to Tiny Giant with the same fused weights.}\label{fig:tiny-subjects}
\end{figure*}
\textbf{Which subjects change most?}
Accuracy rises in nine subjects, led by mathematics (+17.65 points) (Figure~\ref{fig:tiny-subjects}). It corrects 84 greedy errors and introduces 46 new errors.

\textbf{Comparison with SiftSC.}
Tiny Giant corrects 64 SiftSC errors and introduces 44. The 3.40-point gain is not statistically significant (two-sided exact McNemar $p=0.067$).

\textbf{Token use.}
Both methods peak at 16,384 thinking tokens per question (Table~\ref{tab:harness-cost}). Tiny Giant uses more than SiftSC on 498 questions (84.69\%). The 185 questions that use all 16 calls account for 68.64\% of its tokens. Tiny Giant solves 44 of them (23.78\%).

\begin{table}[ht]
\centering\small
\begin{tabular*}{\linewidth}{@{\extracolsep{\fill}}lrr@{}}
\toprule
Statistic & SiftSC & Tiny Giant\\
\midrule
Total & 2,344,778 & 3,977,895\\
Mean & 3,987.72 & 6,765.13\\
Median & 953.5 & 4,068.5\\
90th percentile & 14,247 & 15,730\\
Maximum & 16,384 & 16,384\\
\bottomrule
\end{tabular*}
\caption{Thinking tokens across 588 questions. Per-question totals include all calls.}\label{tab:harness-cost}
\end{table}

\subsection{Iterative Review for General Requests}\label{nav:tiny-giant-6}
The controller checks arithmetic and constraints and runs extracted code in a sandbox (Figure~\ref{fig:tiny-general}). Contradictions trigger revision and reset the pass count. Acceptance requires two consecutive passes using different methods and compliance with format and length requirements. After four rounds or when checks yield no new evidence, the model synthesizes an answer from the records.

\section{Mosaic Decode Implementation and Performance}\label{app:decode-details}
For single-path BF16 decoding, we use four Chinese questions on an RTX 4060 Laptop GPU. Each allows 8,192 thinking tokens and 2,048 answer tokens. We divide total generated tokens by total decoding time, excluding prefill.

Both configurations in Table~\ref{tab:speed} generate the same 1,361 tokens. Decoding time falls from 41.62 to 13.40 seconds ($3.11\times$ speedup). Triton kernel fusion further reduces time to 11.94 seconds at 115.82 tokens/s but changes the sequence, so we exclude it from identical-output speedups.

The BF16 peaks in Table~\ref{tab:mosaic} were measured on Windows with an 8 GB RTX 4060 Laptop GPU. The ratio of the two peaks is $319.79/49.53\approx 6.46$. Table~\ref{tab:speed} compares decoding times for identical outputs.

\subsection{Candidate Construction in Mosaic Decode}\label{app:proposals}
\textbf{Draft head.}
We concatenate two 1,536-dimensional representations from an intermediate and the final layer, project to 640 dimensions, and add a projected anchor embedding. The head shares output weights for the 4,096 most frequent training tokens. Cross-entropy against the main model's soft targets over this subset contributes 75\% of the objective and ground-truth cross-entropy contributes 25\%. Step two conditions on the true first token and receives 0.45 times the first-step loss weight.

At inference we retain eight first-step candidates and predict four second-step candidates conditioned only on the top first token. The three leading branches can reuse these predictions to avoid additional head calls.

\textbf{Offline continuation table.}
From generated training traces we extract suffixes of one to eight tokens and their successors, counting each pair once per trace. For each suffix we keep up to four successors by frequency, requiring at least two traces and a share of at least 1\%.

\textbf{Node allocation.}
A C++ tree builder pools draft, offline, and conversation candidates in a priority queue. Scores favor high draft ranks, frequent offline continuations, and longer, more recent history matches. For duplicate tokens under one parent, we retain the higher score and add a bonus when source scores are close. We insert the highest-scoring candidate until the queue empties or the node budget runs out.

\subsection{Cache Capacity and Step Latency}\label{nav:figures-5}

\begin{table}[!ht]
\centering\small
\begin{tabular*}{\linewidth}{@{\extracolsep{\fill}}lrrr@{}}
\toprule
Slots & Width 1 & Width 9 & Difference\\
\midrule
608 & 10.19 & 11.04 & $+0.85$\\
2,080 & 13.11 & 14.80 & $+1.69$\\
4,128 & 18.14 & 19.43 & $+1.29$\\
10,240 & 32.12 & 32.75 & $+0.63$\\
\bottomrule
\end{tabular*}
\caption{Step latency in ms for a full KV cache scan with a fixed 19-token prompt. The difference is width 9 minus width 1.}\label{tab:kv_capacity}
\end{table}
\needspace{5\baselineskip}\textbf{Cache memory.}
Each KV head in each layer stores both keys and values. For one request the cache size in bytes is
\begin{equation}\label{eq:memory}
M_{\mathrm{KV}}=2L H_{\mathrm{KV}} d_h C b_{\mathrm{elem}}.
\end{equation}
MiniCPM5-1B uses 24 KiB per slot in BF16. Trimming reduces traffic per step while preserving allocated capacity.

At width 1, expanding the cache from 608 to 10,240 slots adds 21.93 ms per step (Table~\ref{tab:kv_capacity}). At 10,240 slots, increasing the width from 1 to 9 adds only 0.63 ms.

\subsection{Single-Path Retrieval and Verification}\label{nav:inference-5}
The single-path decoder uses a static KV cache and chunked prefill (Figure~\ref{fig:inference_pipeline}).
The retriever appends the main model's confirmed next token as an anchor to committed history and tries suffix lengths 8, 6, and 4 in order. Each suffix indexes only its latest occurrence with a successor. Without a sufficiently long continuation, we verify the anchor alone.

\begin{center}
\begin{minipage}{.98\linewidth}
\small\hrule\smallskip
\refstepcounter{reportalgorithm}\textbf{Algorithm \thereportalgorithm\quad Greedy verification and width updates}\par
\smallskip\hrule\smallskip
1.\ Initialize the candidate cap $k=4$ with default maximum 8.\par
2.\ Retrieve $m\le k$ candidates and reserve one anchor slot. Select the bucket and graph for $w=m+1$.\par
3.\ Compare candidates with position-wise target argmax predictions. Let $a$ count consecutive matches from the start.\par
4.\ Commit the anchor and first $a$ candidates, checking stop markers and remaining budget. Discard the mismatch and its suffix.\par
5.\ If $m>0$ and $a=m$, set $k\gets\min(8,2k)$. If $2a<m$, set $k\gets\max(2,\lfloor k/2\rfloor)$. Otherwise retain $k$.\par
\smallskip\hrule
\end{minipage}
\end{center}

\subsection{Retrieval Width and Output Agreement}\label{nav:inference-6}

For Table~\ref{tab:width}, we generate 256 tokens on each of eight questions and include prefill and graph capture in the timing. A match requires token-for-token agreement with the entire output at candidate cap 8.

\begin{table}[!ht]
\centering\small\setlength{\tabcolsep}{3.5pt}
\begin{tabular}{@{}rrrrr@{}}
\toprule
Cap & Rounds & Accepted & TPS & Matches\\
\midrule
8 &1,569&479/797&128.16&8/8\\
16&1,580&468/826&127.30&5/8\\
32&1,426&622/974&140.60&0/8\\
64&1,407&641/1,117&139.78&1/8\\
\bottomrule
\end{tabular}
\caption{Throughput and output agreement by candidate cap. Acceptance is the ratio of accepted to proposed tokens.}\label{tab:width}
\end{table}

At cap 32, each round commits $2048/1426=1.44$ tokens on average versus 1.31 at cap 8. Throughput rises by 9.7\%, but all eight sequences diverge. Cap 64 saves another 19 rounds yet lowers throughput.

\textbf{Fixed-length generation.} With generation fixed at 128 tokens per question, cache trimming increases throughput from 30.6 to 97.5 tokens/s with identical tokens on all eight questions. Fixed lengths remove timing differences due to early stopping.

Multi-turn and long-context tests also preserve token-level agreement.

\end{document}